\documentclass[runningheads]{llncs}
\usepackage[T1]{fontenc}
\usepackage[utf8]{inputenc}
\usepackage{graphicx}
\usepackage{booktabs}
\usepackage{multirow}
\usepackage{amsmath,amssymb}
\usepackage{xcolor}
\usepackage{url}
\usepackage{hyperref}
\usepackage[capitalise,noabbrev]{cleveref}

\graphicspath{{figures/}}

\newcommand{\ttoi}{T$\rightarrow$I}
\newcommand{\itot}{I$\rightarrow$T}
\newcommand{\svo}{SVO-Probes}

\newcommand{\qemb}{Qwen3-VL-Embed}
\newcommand{\repolink}{\url{https://github.com/ivana-13/matching-decisions-retrieved-pairs}}

\begin{document}

\title{Accuracy Is Not a Threshold: Image--Text Matching Decisions on Retrieved Pairs}
\titlerunning{Image--Text Matching Decisions on Retrieved Pairs}
\author{Ivana Be\v{n}ov\'{a}\inst{1,2} \and
Michal Gregor\inst{2} \and
Jaroslav Kop\v{c}an\inst{2} \and
Mari\'{a}n \v{S}imko\inst{2}}
\authorrunning{I. Be\v{n}ov\'{a} et al.}
\institute{Faculty of Informatics, Brno University of Technology, Brno, Czech Republic \and
Kempelen Institute of Intelligent Technologies, Bratislava, Slovakia}
\maketitle

\begin{abstract}
Vision--language models (VLMs) are commonly evaluated with image--text matching (ITM) benchmarks, where a model has to decide whether an image and a caption match and the incorrect pairs are handcrafted. We call this binary classification of a pair by a model a matching decision. The same decision is made in retrieval, where matching heads, prompted VLMs and multimodal re-rankers re-rank or filter the top candidates returned by an embedding model. These candidates are similar to each other, and telling them apart needs the fine-grained understanding that ITM benchmarks test, so a decision with a higher ITM accuracy should re-rank them better. In this paper, we test this expectation. We use \svo{} as the ITM benchmark and, with its images and captions as candidates, as a retrieval collection. For 100 caption queries and 100 image queries, the top-10 candidates of five embedding models were judged by human annotators, and we re-rank these lists with seven matching decisions. We find that ITM accuracy orders the decisions correctly but says nothing about the size of their effect. The matching heads of BLIP-2 and FLAVA have almost the same accuracy (63.4\% and 62.4\%), yet re-ordering by the BLIP-2 head raises the judged Success@1 by 6 to 8 points while re-ordering by the FLAVA head lowers it by 5 to 7. Every decision loses much of its gain when it is used as a filter at its own threshold, and none of the gains is visible when only the benchmark's annotated pair of a query counts as correct. Our findings suggest that a matching decision meant for retrieval should be selected on judged retrieved pairs and used as a score rather than as a filter.

\end{abstract}

\section{Introduction}
\label{sec:intro}

Vision--language models (VLMs) are commonly evaluated for fine-grained understanding with image--text matching (ITM) benchmarks. In \svo{}~\cite{hendricks2021probing}, a caption comes with a positive and a negative image in which the subject, the verb or the object differs from the caption. The answer of a model is a binary classification of the pair, which a matching head, a prompted generative VLM or a re-ranker gives by thresholding its score. The understanding of a model is scored by its ITM accuracy, the share of balanced pairs it answers correctly~\cite{hendricks2021probing,bugliarello2023measuring}. We call such a model, together with its threshold, a matching decision.

\begin{figure}[t]
\centering
\includegraphics[width=\linewidth]{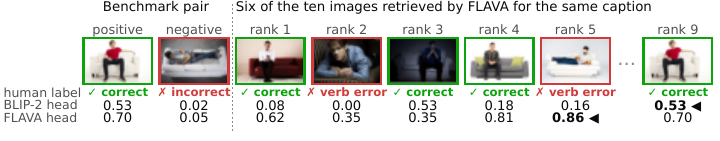}
\caption{The caption ``The man sits on the sofa.'': its benchmark pair and six of the ten images FLAVA retrieves for it, with the human label and each head's match probability ($\blacktriangleleft$: the image it puts first). Both heads answer the benchmark pair correctly, yet the FLAVA head puts a verb error first and the BLIP-2 head the positive from rank 9.}
\label{fig:example}
\end{figure}

Matching decisions are also used inside retrieval systems. ALBEF, BLIP and BLIP-2 retrieve in two stages: the image and text embeddings of their encoders rank the whole collection, and the matching head then re-ranks the top candidates, 128 or 256 of them~\cite{li2021align,li2022blip,li2023blip2}. Text retrieval has the same design, with a cross-encoder as the second stage~\cite{nogueira2019passage}, and Qwen3-VL-Reranker is released for this stage~\cite{qwen3vlembedding2026}. Whoever builds such a system has to choose the model for this stage, and also a threshold if it is to filter candidates. The candidates that reach this stage are similar to the query and to each other, since they were selected for this similarity: in \cref{fig:example}, the images retrieved for ``The man sits on the sofa.'' all show a man and a sofa, and the incorrect ones differ in what the man does. Telling such candidates apart is the fine-grained understanding that ITM benchmarks test, so one would expect a matching decision with a higher ITM accuracy to re-rank them better. The retrieved pairs, however, are not the benchmark's pairs: many are correct but unlabelled, and the incorrect ones are wrong in ways no benchmark designer wrote down.

To test the expectation, we use \svo{} in a second role, as a retrieval collection. The benchmark's annotations pair each caption with one positive image, so a Success@1 that counts only these annotated pairs as correct treats every other retrieved item as incorrect, including the many that match the query~\cite{chun2022eccv,parekh2021crisscrossed}. We therefore reuse the judged lists of our companion study that compares embedding models~\cite{benova2026probe}: the top-10 lists of five of these models for 100 caption and 100 image queries, every query--candidate pair labelled by human annotators as correct or incorrect.

We ask three questions. (RQ1) How well does each decision separate correct from incorrect retrieved pairs? (RQ2) Does re-ordering a top-10 list by it improve the judged Success@1? (RQ3) Which errors does it let through? Our experiments show that ITM accuracy orders the decisions correctly but predicts neither the size nor the direction of their effect on the lists. We release the stored decisions and the analysis code with the judged lists.\footnote{\repolink}

\paragraph{Related work.}
Matching benchmarks with handcrafted negatives cover many phenomena beyond verbs~\cite{parcalabescu2021valse,thrush2022winoground,ma2023crepe,yuksekgonul2023when}, and their negatives carry artefacts that a text-only model can exploit~\cite{hsieh2023sugarcrepe}. Two studies show that a gain on such pairs need not carry over: when BiVLC adds the text-to-image direction to SugarCrepe, the conclusions of earlier work change~\cite{miranda2024bivlc}, and fine-tuning CLIP on hard negatives raises its benchmark scores while making it reject hard positives~\cite{kamath2024hardpositive}. Retrieve-and-re-rank pipelines with a cross-attention re-ranker were studied for image--text retrieval~\cite{miech2021thinking,geigle2022retrieve}, and generative VLMs are now prompted or trained as the re-ranker~\cite{lin2025mmembed,liu2025lamra,qwen3vlembedding2026}. These re-rankers are evaluated on the annotated pairs of Flickr30K and COCO, where every unannotated candidate counts as wrong although many match~\cite{parekh2021crisscrossed,chun2022eccv}. To our knowledge, no previous work has asked whether the ITM accuracy of a matching decision predicts its effect on judged retrieved lists.

\section{Setup}
\label{sec:protocol}

\paragraph{Benchmark and judged lists.}
We use \svo{}~\cite{hendricks2021probing} in two roles. As the ITM benchmark, it has 33,685 triplets of a caption, a positive image and a negative image, and a decision is scored on the two pairs of each triplet. As a retrieval collection, its 13,285 images are the candidates of a caption query (\ttoi{}) and its 10,978 captions those of an image query (\itot{}); the \emph{strict} Success@1 counts only a benchmark positive of the query as correct. The judged lists cover 100 random caption queries and 100 random image queries, with the top 10 candidates of five embedding models for each: CLIP ViT-L/14~\cite{radford2021learning}, the BLIP-2 Q-Former~\cite{li2023blip2}, FLAVA~\cite{singh2022flava}, SigLIP2~\cite{tschannen2025siglip2} and \qemb{}~\cite{qwen3vlembedding2026}. The order in which a model returned its ten candidates, by their similarity with the query, is the \emph{original order} of the list. Every list was labelled blind to its model, the image-query lists of the first four models by three annotators with a majority vote (Fleiss' $\kappa$ 0.64) and the other lists by one expert; a pair is correct when the caption describes the image fully, and an incorrect pair carries the wrong role (subject, verb or object).

\paragraph{Matching decisions.}
The \emph{BLIP head}~\cite{li2022blip} (ViT-B, the COCO retrieval checkpoint), the \emph{BLIP-2 head} of the same BLIP-2 model and the \emph{FLAVA head} are the image--text matching heads of these models; their match probability is the score and 0.5 the threshold. The \emph{Qwen2.5-VL prompt} asks the zero-shot Qwen2.5-VL-7B-Instruct model whether the image matches the caption in subject, verb and object; the score is the probability of ``yes'' against ``no'' at the first generated token, the threshold 0.5. The \emph{\qemb{} yes/no} decision embeds the pair under a classification instruction and scores it by the difference of its similarities with the embeddings of ``Yes'' and ``No'', the threshold 0. \emph{Qwen3-VL-Reranker}~\cite{qwen3vlembedding2026} is a released multimodal re-ranker (2B parameters) with its default instruction; its score is the same probability of ``yes'' against ``no'', the threshold 0.5. \emph{Grounding CLIP}~\cite{vongala2025compositional} is a training-free compositional score: it adds the CLIP ViT-L/14 embeddings of the subject and object regions found by Grounding DINO, weighted by their similarity with their phrases, to the whole-image embedding before the cosine with the caption; it has no threshold, so its benchmark number is the pairwise accuracy. Per pair, the heads cost a 0.2--1.1B-parameter forward pass, the two Qwen3 decisions a 2B one and the prompt a 7B one.

\paragraph{Measures.}
We report the AUC of each matching decision's score over all judged pairs, and the share of judged-correct pairs its default threshold accepts (TPR) and of judged-incorrect pairs it rejects (TNR). Inside a top-10 list we compare the AUC of its score with that of the original order. We then use each decision on the lists in two ways. As a re-ranker, it re-orders the ten candidates by its score, with ties kept in the original order. As a filter, it moves the candidates it accepts in front of those it rejects. We measure the judged Success@1 before and after; the first candidate counts when it is judged correct, whether it is the benchmark positive or not. Two further variants are tuned on the judged lists of the other queries in ten random folds: a filter whose threshold maximises the judged Success@1 of the training lists, and a re-ordering by the score interpolated with the embedding model's similarity (both standardised inside the list), with the weight tuned likewise. Every change is tested with a paired randomisation test on the per-query differences~\cite{smucker2007comparison}, with Holm's correction~\cite{holm1979simple} over the ten list-and-direction cells of a decision for the per-list changes and over the fourteen decision-and-direction cells for the mean changes.

\section{Results}
\label{sec:results}

\paragraph{ITM accuracy orders the decisions but hides how their thresholds behave (RQ1).}
\cref{tab:decisions} compares the seven decisions on the benchmark and on the human-judged pairs. The six thresholded decisions have the same order by ITM accuracy as by the AUC of their score over the judged pairs (Spearman's $\rho$ 1.00), so the accuracy tells which decision separates correct from incorrect retrieved pairs better, but not by how much: both BLIP-2 and FLAVA have an ITM accuracy around 63\%, yet the BLIP-2 head separates the retrieved pairs with a clearly higher pool AUC than the FLAVA head. Inside a top-10 list the candidates already come in the original order, and a decision can improve the list only if its score separates the correct candidates from the incorrect ones better than this order does. Six decisions do; the FLAVA head does not: its AUC inside the lists is below the 0.62 of the original order. A likely reason is training: the BLIP and BLIP-2 heads learn from hard negatives, the most similar pairs of a batch under their own encoders~\cite{li2022blip,li2023blip2}, much like retrieved candidates, whereas the FLAVA head learns from unmatched pairs not selected for similarity~\cite{singh2022flava}. The BLIP-2 head is strict: it rejects most pairs, the correct ones included, on the benchmark and even more so on the retrieved pairs, and the BLIP head leans the same way. The \qemb{} decision is lenient: it accepts almost every benchmark positive and about half of the incorrect retrieved pairs. Only the prompt and the re-ranker accept and reject in balance. Finally, the retrieved pairs are harder than the handcrafted ones: every decision rejects fewer of the incorrect retrieved pairs than of the benchmark negatives, by 5 to 26 points of TNR.

\begin{table}[t]
\centering
\caption{The seven decisions on \svo{}: ITM accuracy, TPR and TNR (\%) on the benchmark ($\dagger$: pairwise accuracy, no threshold); AUC of the score over the judged pairs and inside the top-10 lists (last row: the original order); TPR and TNR (\%) on the judged pairs (caption / image queries); share of the judged-incorrect pairs the default decision accepts, by the wrong role.}
\label{tab:decisions}
\footnotesize
\setlength{\tabcolsep}{4pt}
\resizebox{\linewidth}{!}{\begin{tabular}{l ccc cc c cc ccc}
\toprule
& \multicolumn{3}{c}{Benchmark (\%)} & \multicolumn{2}{c}{Pool AUC} & List & \multicolumn{2}{c}{Pool (\%)} & \multicolumn{3}{c}{Accepted errors (\%)}\\
\cmidrule(lr){2-4}\cmidrule(lr){5-6}\cmidrule(lr){8-9}\cmidrule(lr){10-12}
Decision & Acc. & TPR & TNR & \ttoi{} & \itot{} & AUC & TPR & TNR & Subj. & Verb & Obj.\\
\midrule
BLIP head & 77.2 & 61 & 94 & 0.76 & 0.70 & 0.76 & 53/37 & 82/83 & 11 & 23 & 13 \\
BLIP-2 head & 63.4 & 28 & 98 & 0.69 & 0.65 & 0.72 & 24/13 & 93/93 & 7 & 8 & 5 \\
FLAVA head & 62.4 & 47 & 78 & 0.60 & 0.55 & 0.58 & 50/47 & 63/61 & 35 & 42 & 33 \\
Qwen2.5-VL prompt & 86.8 & 81 & 93 & 0.88 & 0.88 & 0.87 & 75/75 & 83/83 & 12 & 20 & 14 \\
\qemb{} yes/no & 84.2 & 94 & 75 & 0.82 & 0.83 & 0.82 & 90/93 & 58/49 & 44 & 43 & 50 \\
Qwen3-VL-Reranker & 84.1 & 78 & 90 & 0.82 & 0.82 & 0.82 & 70/67 & 79/80 & 11 & 27 & 18 \\
Grounding CLIP$^{\dagger}$ & 84.9 & -- & -- & 0.60 & 0.67 & 0.69 & -- & -- & -- & -- & -- \\
\midrule
Original order &  &  &  &  &  & 0.62 &  &  &  &  &  \\
\bottomrule
\end{tabular}
}
\end{table}

\begin{figure}[t]
\centering
\includegraphics[width=\linewidth]{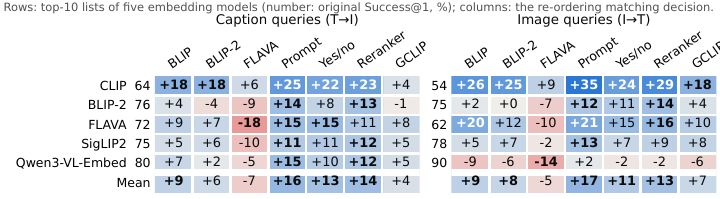}
\caption{Change in the judged Success@1 (points) when the top-10 list of an embedding model (row; number: its original Success@1) is re-ordered by the score of a matching decision (column). Last row: mean over the five lists, the Score columns of \cref{tab:rerank}. Bold: significant after Holm correction ($p<0.05$).}
\label{fig:rerank}
\end{figure}

\paragraph{Decisions that separate the lists better than their original order improve them (RQ2).}
\cref{fig:rerank} shows how much each decision changes the judged Success@1 of each list, and the Score columns of \cref{tab:rerank} are the means of these changes over the five lists, the last row of the figure. Every decision but the FLAVA head improves the lists, in the order of their ITM accuracy (Spearman's $\rho$ 0.94): the three Qwen-based decisions by 11 points or more, the BLIP head by 9, the BLIP-2 head by 6 or more, and Grounding CLIP by 4 or more. The FLAVA head lowers it by 5 and 7 points. The two heads with the same accuracy thus move the lists in opposite directions. Neither change alone is significant in both directions after the correction, but their difference of 12 to 13 points is ($p<0.001$), and it is found in 89\% of random subsets of 50 queries. The accuracy therefore gives the order of the decisions but not the distance between them: one point of accuracy separates a gain from a loss, while the 14 points between the BLIP and BLIP-2 heads buy 1 to 3. The gains are largest on the weakest lists; no decision significantly improves the strongest list. Judged MRR and nDCG@10 move the same way.

\begin{table}[t]
\centering
\caption{Mean change in the judged Success@1 over the five lists (points): re-ordering by the score, the default decision as a filter, the filter with a tuned threshold, the score interpolated with the embedding similarity (+Sim.), and the score re-ordering under the strict Success@1 (Strict). Holm-corrected randomisation tests against the original order: $^{**}$ $p<0.01$, $^{*}$ $p<0.05$.}
\label{tab:rerank}
\footnotesize
\setlength{\tabcolsep}{4pt}
\resizebox{\linewidth}{!}{\begin{tabular}{l ccccc c ccccc}
\toprule
& \multicolumn{5}{c}{\ttoi{} (caption queries)} & & \multicolumn{5}{c}{\itot{} (image queries)}\\
\cmidrule(lr){2-6}\cmidrule(lr){8-12}
Decision & Score & Filter & Tuned & +Sim. & Strict & & Score & Filter & Tuned & +Sim. & Strict\\
\midrule
BLIP head & $+$8.6$^{**}$ & $+$5.0$^{**}$ & $+$3.2 & $+$7.0$^{*}$ & $+$2.0 &  & $+$8.8$^{**}$ & $+$5.2$^{*}$ & $+$4.6$^{*}$ & $+$8.0$^{*}$ & $+$3.8 \\
BLIP-2 head & $+$5.8 & $+$6.6$^{**}$ & $+$5.0 & $+$8.0$^{**}$ & $+$1.2 &  & $+$7.6$^{*}$ & $+$2.6 & $+$4.6$^{*}$ & $+$6.6$^{*}$ & $+$4.4 \\
FLAVA head & $-$7.2 & $-$0.8 & $-$1.0 & $+$0.0 & $-$3.8 &  & $-$4.8 & $-$2.0 & $+$0.6 & $+$0.0 & $-$7.8$^{*}$ \\
Qwen2.5-VL prompt & $+$16.0$^{**}$ & $+$11.2$^{**}$ & $+$10.4$^{**}$ & $+$14.8$^{**}$ & $+$1.4 &  & $+$16.6$^{**}$ & $+$10.8$^{**}$ & $+$11.8$^{**}$ & $+$16.6$^{**}$ & $-$1.8 \\
\qemb{} yes/no & $+$13.2$^{**}$ & $+$4.2$^{*}$ & $+$10.0$^{**}$ & $+$13.2$^{**}$ & $+$1.4 &  & $+$11.0$^{**}$ & $+$3.6$^{**}$ & $+$9.0$^{**}$ & $+$12.4$^{**}$ & $-$3.8 \\
Qwen3-VL-Reranker & $+$14.2$^{**}$ & $+$7.2$^{**}$ & $+$9.8$^{**}$ & $+$14.2$^{**}$ & $+$6.0 &  & $+$13.2$^{**}$ & $+$9.2$^{**}$ & $+$9.0$^{**}$ & $+$13.6$^{**}$ & $+$2.6 \\
Grounding CLIP$^{\dagger}$ & $+$4.2 & -- & $+$1.6 & $+$2.8 & $-$0.6 &  & $+$6.8 & -- & $+$1.2 & $+$6.8$^{*}$ & $-$1.0 \\
\bottomrule
\end{tabular}
}
\end{table}

\paragraph{As a filter, or under the strict Success@1, most of the effect disappears.}
As a filter at its default threshold (the Filter columns of \cref{tab:rerank}), every improving decision keeps only part of its gain; the lenient \qemb{} decision keeps about a third, because its filter lets about half of the incorrect candidates through. Tuning the threshold on the judged lists of the other queries helps only the \qemb{} decision, and the tuned filters of the three Qwen-based decisions still stay below their scores. Interpolating the score with the embedding similarity changes the improving decisions by less than 3 points and removes the loss of the FLAVA head. The strict Success@1, which counts only the benchmark positives as correct, shows none of this: they are 4\% of the judged-correct candidates, so the same re-orderings move it by at most 8 points in either direction, and none of these changes is significant but one loss of the FLAVA head. Each single annotator of the triple-annotated lists gives the same picture as the majority vote.
\paragraph{Verb errors pass most often (RQ3).}
Five decisions accept verb errors more often than subject or object errors, by 2 to 10 points (\cref{tab:decisions}); the \qemb{} decision is the exception and accepts object errors most often.

\section{Conclusion and Limitations}
\label{sec:conclusion}

We asked whether the ITM accuracy of a matching decision on a fine-grained benchmark tells how well it re-ranks the top-10 lists of an embedding model. It tells only the order of the decisions: the BLIP-2 and FLAVA heads have almost the same accuracy, yet one raises the judged Success@1 and the other lowers it, and a zero-shot prompted VLM re-ranks as well as a trained re-ranker. As a filter at its default threshold, a decision keeps only part of its gain, because some thresholds are strict and others lenient, which the TPR and TNR show and the accuracy hides. Under the benchmark's own annotated pairs, none of the gains is visible. A decision for re-ranking should therefore be chosen on judged retrieved pairs, used as a score rather than a filter, and reported with its TPR and TNR. Limits: one benchmark, depth 10, and one annotator, an author, for most lists.

\bibliographystyle{splncs04}
\bibliography{refs}

\end{document}